\documentclass[10pt,a4paper]{article}
\usepackage{ichnia-report}
\definecolor{GroupGray}{HTML}{D8DDE3}
\newcommand{\reportauthors}{The Ichnia Project Team\footnote{\normalfont The full author list is provided in the \hyperref[sec:contribution]{Contributions and Acknowledgments} section.}}

\begin{document}
\newgeometry{left=15mm,right=15mm,top=10mm,bottom=15mm}
\thispagestyle{empty}
\noindent\begin{minipage}[b]{.45\linewidth}
\includegraphics[width=25mm]{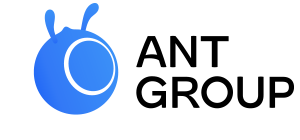}\hspace{2.5mm}\raisebox{-0.2mm}[0pt][0pt]{\includegraphics[height=13.3mm]{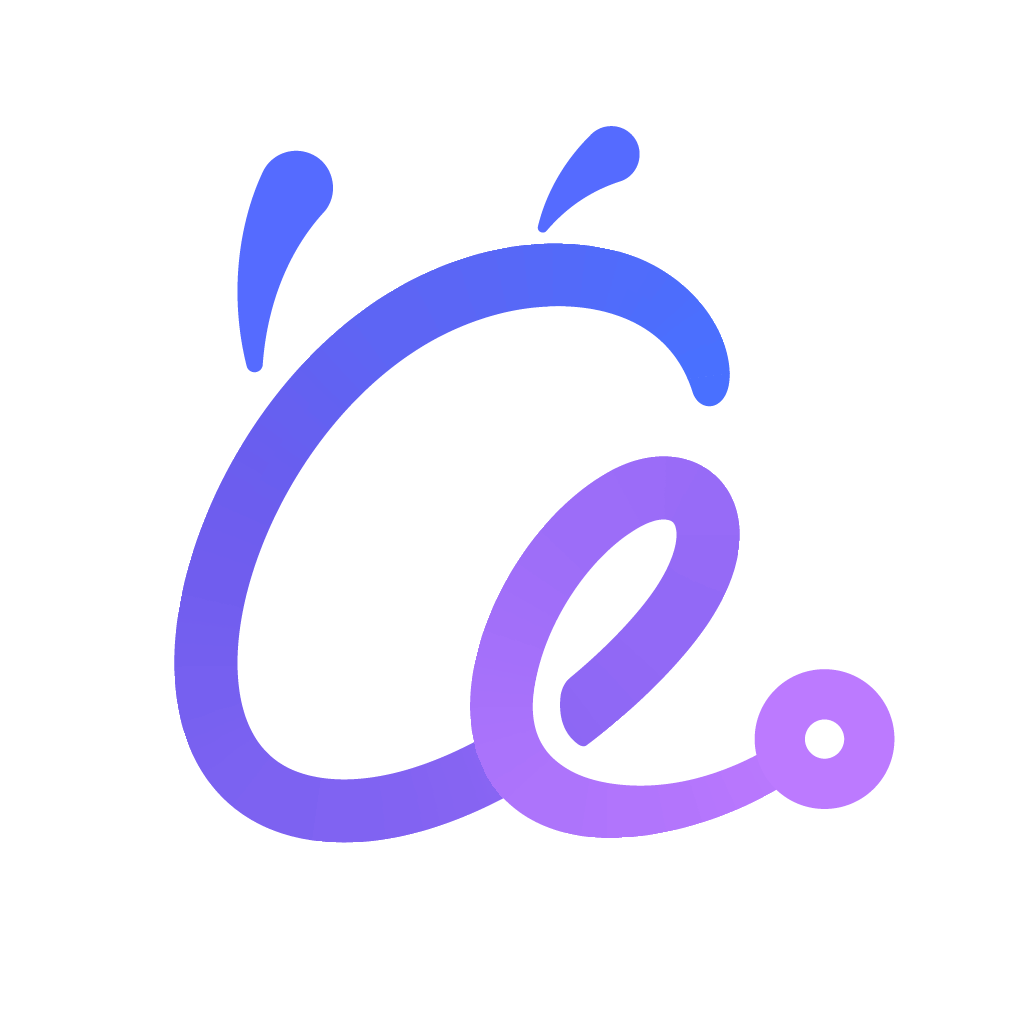}}
\end{minipage}
\par\vspace{-8pt}\noindent{\color{black!65}\rule{\linewidth}{.65pt}}
\vspace{1mm}
\begin{center}
{\rmfamily\bfseries\fontsize{17}{21}\selectfont\color{black}
Ichnia: From General to Medical Deep Research\par}
\vspace{3mm}
{\large\bfseries\reportauthors\strut\par}
\vspace{2pt}

\vspace{5mm}
{\rmfamily\bfseries\fontsize{12}{15}\selectfont Abstract\par}
\vspace{3mm}
\begin{minipage}{160mm}
\fontsize{10.5}{13.1}\selectfont
\setlength{\parindent}{0pt}
Deep research agents search iteratively to answer factual questions or synthesize evidence from multiple sources into reports. In medicine, these agents must assess the strength and applicability of evidence and determine when new findings warrant revising scientific understanding or clinical recommendations. We introduce Ichnia, a family of 35B-A3B agents for general (Ichnia-base) and medical (Ichnia-med) deep research. To preserve key information across context compression, both agents maintain a structured research state that records candidate answers, supporting and conflicting evidence, and open questions. Each state update is checked against tool outputs to maintain consistency and source traceability. Training combines supervised fine-tuning and reinforcement learning on multi-step research tasks, with trajectories selected for factual accuracy, evidence support, and search quality. Ichnia-med additionally draws on medical literature curated for relevance and timeliness and receives specialized training in medical evidence synthesis. Ichnia-base led agents below 40B parameters across six general benchmarks, scoring 88.1\% on BrowseComp and 63.5\% on the text-only subset of Humanity’s Last Exam with tools. Ichnia-med scored 52.4/100 on MedProbeBench for guideline generation and 20.8/100 on GuideEvo-Bench for guideline revision, leading compact agents and outperforming two of three larger open-weight models on each benchmark. Analysis of execution traces showed that Ichnia reformulated queries in response to new clues and adjusted the balance between search and reading across tasks. We will open-source Ichnia-base and release a subset of our training data to support further research on medical evidence synthesis and guideline updates, helping connect emerging medical evidence with clinical practice.

\end{minipage}
\end{center}
\begin{figure}[H]
\centering
\includegraphics[width=160mm]{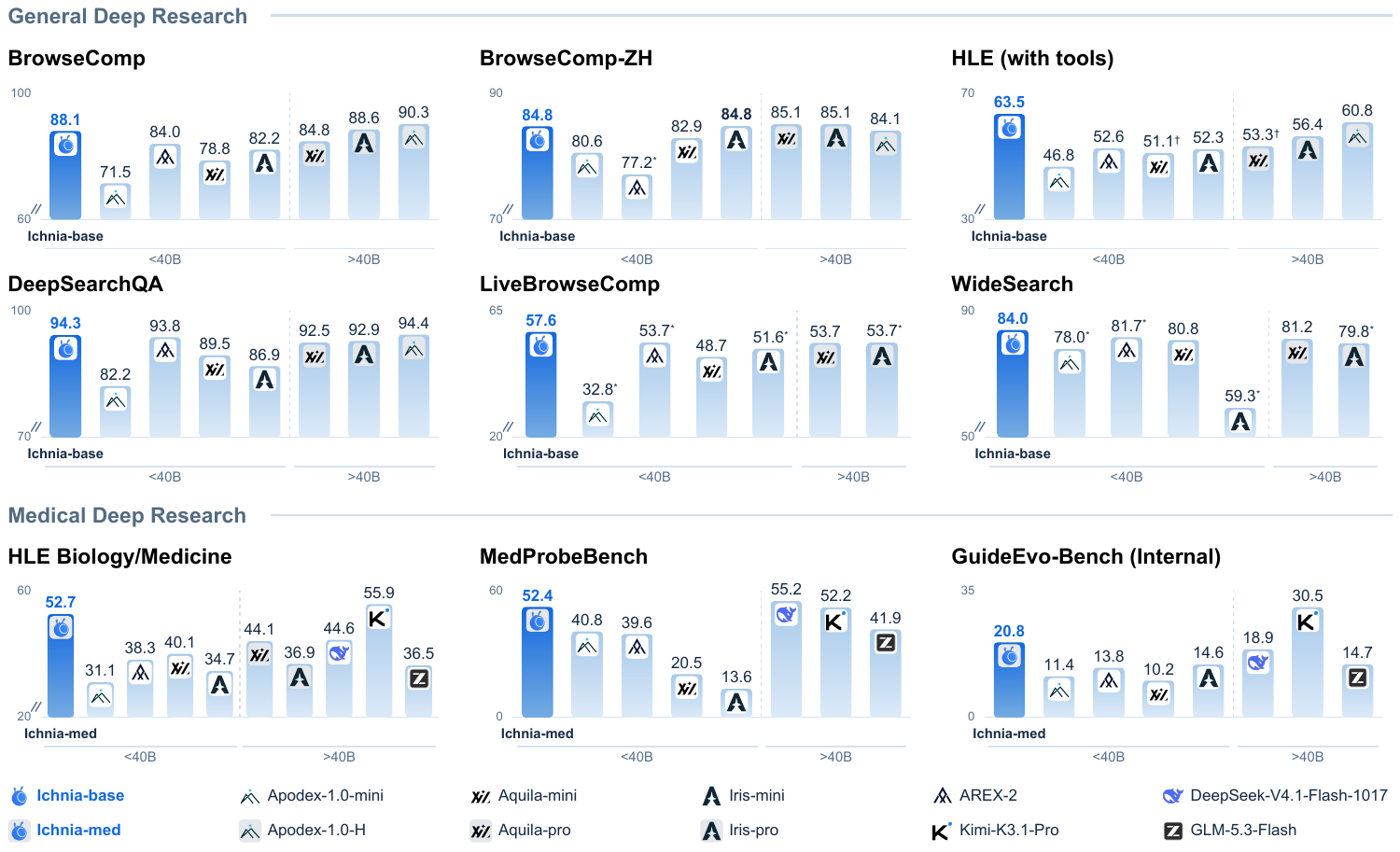}
\captionsetup{font=footnotesize,skip=5pt,width=160mm}
\caption{\textbf{Performance on general and medical deep research benchmarks.} Dark blue denotes Ichnia; bold scores mark the best results below 40B parameters. Higher is better; axis breaks indicate nonzero baselines. HLE uses text-only inputs unless marked $\dagger$ (full set). Starred results and all reference-model results on the three medical benchmarks were reproduced.}
\label{fig:1}
\end{figure}
\restoregeometry
\setcounter{tocdepth}{2}
\begingroup
\hypersetup{linkcolor=black}
\setlength{\parskip}{0pt}
\makeatletter
\renewcommand{\tableofcontents}{%
  {\Large\rmfamily\bfseries\color{black} Contents\par}%
  \vspace{15pt}\@starttoc{toc}}
\makeatother
\tableofcontents
\endgroup
\clearpage
\section{Introduction}
\label{sec:intro}

A central challenge for deep research agents is to draw well-supported conclusions from information scattered across sources~\citep{shao2024storm}. Their outputs generally take two forms: verifiable answers to factual questions~\citep{tongyi2026deepresearch} and research reports that synthesize evidence across sources~\citep{li2025webthinker}. In medicine, this challenge extends to assessing the strength and applicability of evidence and determining when new findings warrant changes in scientific understanding or clinical recommendations. Clinical practice guidelines make these requirements concrete: developing recommendations requires judging what the available evidence supports for specific patient populations and clinical settings, while updating them requires determining whether new evidence justifies retaining, revising, or withdrawing existing recommendations~\citep{akl2017livingguidelines}.

We introduce Ichnia, a family of compact agents based on Qwen3.6-35B-A3B for general (Ichnia-base) and medical (Ichnia-med) deep research. Both agents maintain a structured research state that tracks candidate answers, supporting and conflicting evidence, and open questions throughout long-horizon investigations (\cref{fig:2}). Before committing an update, Ichnia checks the proposed state for structural consistency and verifies the traceability of its evidence entries to recorded tool outputs. The validated state is carried across context compression, preserving the evidence and unresolved questions needed to revisit earlier conclusions. To develop these research capabilities, we construct multi-hop questions across general and medical domains by linking clues across entities and varying the required search breadth and depth. Each clue is verified against its source, and only questions requiring sustained search are retained. We select training trajectories for answer correctness, evidence grounding, and search efficiency while preserving diversity in search strategies. Ichnia-base undergoes supervised fine-tuning (SFT) on these trajectories, followed by reinforcement learning (RL) to refine its search policy. Building on the trained Ichnia-base, we develop Ichnia-med through additional supervised fine-tuning on medical research trajectories, including report writing grounded in clinical and scientific evidence. Alongside web search, Ichnia-med uses a dedicated medical literature retrieval tool to access studies and guidelines from authoritative sources, curated for continued clinical relevance and grouped by level of evidence.

We first evaluated Ichnia-base on six general deep research benchmarks that assess the depth of investigation and breadth of evidence gathering across sources. We then evaluated Ichnia-med on biomedical knowledge and reasoning, evidence synthesis for guideline development, and guideline revision. For guideline-oriented evidence synthesis, MedProbeBench~\citep{liu2026medprobebench} compares the agent’s report with an expert reference to measure coverage of key claims, while assessing factual consistency, search effectiveness, and overall report quality. For guideline revision, we introduce GuideEvo-Bench, an internal benchmark built from successive versions of published clinical guidelines. The agent reviews earlier recommendations using evidence available by a specified cutoff date and explains whether to retain, revise, add, or withdraw them. The later guideline is used to evaluate these decisions and their supporting evidence.

As shown in \cref{fig:1}, Ichnia-base ranked first or joint first among the evaluated agents with fewer than 40 billion parameters on all six general deep research benchmarks, achieving 88.1\% accuracy on \mbox{BrowseComp}~\citep{browsecomp2025}, 63.5\% accuracy on the text-only subset of Humanity’s Last Exam (HLE)~\citep{phan2025hle} with tool access, and 84.0\% Item F1 Max@4 on WideSearch~\citep{widesearch2025}. It also outperformed the larger reference systems on \mbox{LiveBrowseComp}~\citep{livebrowsecomp2026} and WideSearch and nearly matched the strongest reference on DeepSearchQA~\citep{deepsearchqa2026}. Ichnia-med led the compact agents across all three medical benchmarks, achieving 52.7\% accuracy on the HLE Biology/Medicine subset, which assesses specialized biomedical knowledge and reasoning. It scored 52.4 on MedProbeBench for guideline-oriented evidence synthesis and 20.8 on GuideEvo-Bench for guideline revision. These scores exceeded those of the untuned backbone by 14.2 and 10.3 points, respectively, and surpassed those of two of the three larger open-weight models evaluated on each benchmark. On MedProbeBench, its factual consistency score reached 91.7, compared with 36.0 for the untuned backbone. Analysis of execution traces showed that Ichnia checked candidate answers against source constraints and revised its search direction when retrieved evidence contradicted its working assumptions. It also adjusted the balance between search and reading across tasks, favoring exploratory search for questions with multiple interdependent constraints and allocating a greater share of tool calls to source inspection for broad evidence gathering. We will open-source Ichnia-base and release a subset of our training data, including research trajectories, to support further research on medical evidence synthesis and guideline updates. By making these research processes available for inspection and further development, we aim to help connect emerging medical evidence with clinical practice.\looseness=-1

\section{Design Principles}
\label{sec:principles}

\begin{figure}[!t]
\centering
\includegraphics[width=\linewidth]{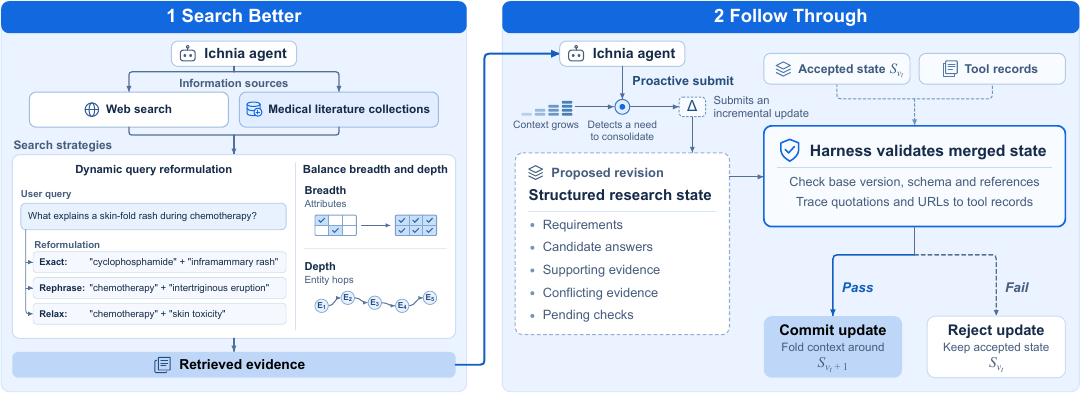}
\caption{\textbf{Design principles of Ichnia: search better and follow through.} Left: web search, medical literature access, and adaptive search strategies support evidence retrieval. Right: the agent proposes incremental updates; the harness checks the complete merged state for version consistency, structural validity, and source traceability before commitment and context folding.}
\label{fig:2}
\end{figure}

Long-horizon deep research faces two core challenges: locating reliable evidence across scattered sources, and tracking what has been established as an investigation grows. We therefore design Ichnia around two complementary principles---learning effective information seeking and maintaining an evidence-grounded research state (\cref{fig:2}).

\paragraph{Learning effective information seeking}
Effective information seeking depends on both information access and search strategy. On the access side, while open-web search provides broad coverage, authoritative medical studies and clinical guidelines are not consistently surfaced by web search; we therefore layer a curated corpus of biomedical studies and clinical guidelines for \med{} (\cref{sec:specialization}), supporting evidence synthesis and updating clinical conclusions as new studies emerge~\citep{shojania2007currency}. Beyond information access, clues returned in each turn guide subsequent searches~\citep{yao2023react,trivedi2023ircot}. The agent learns to narrow, rephrase, or relax unproductive queries and pivot when evidence contradicts its working hypothesis. Search strategy also adapts to task structure: depth-oriented tasks rely on frequent multi-hop searching to connect scattered clues, whereas breadth-oriented tasks emphasize deeper reading once sources are located to gather attributes systematically; our training covers both regimes, enabling the agent to balance broad searching against focused reading according to task demands~\citep{jeong2024adaptiverag}.

\paragraph{Maintaining an evidence-grounded research state}
As tool observations, intermediate inferences, and unproductive paths accumulate across turns, verified facts, open constraints, and source provenance readily degrade~\citep{yu2026memagent}. We therefore make state maintenance an active step in the research loop: when consolidation is warranted, the agent proactively submits incremental updates to task requirements, candidate answers, supporting and conflicting evidence, and pending checks. The harness commits each revision and folds prior context only after verifying structural consistency and source traceability, preserving explicit links to source evidence so earlier judgments can be revisited reliably (\cref{sec:agent}).

\section{The Ichnia Agent}
\label{sec:agent}

\subsection{Formulation}
\label{sec:agent-formulation}

Ichnia runs as a single-agent ReAct loop within a finite turn budget. Let $Q$ denote the question, $\mathcal{T}$ the available tools, $S_{v_t}$ the latest accepted research state at version $v_t$ (initially empty, $v_0=0$), and $H_t$ the interaction history since the last context fold. At turn $t$, conditioned on $(Q,\mathcal{T},S_{v_t},H_t)$, the agent reasons and takes one of three actions: issuing retrieval calls (possibly in parallel), submitting a research-state update, or producing a final answer. The harness assigns each retrieval output an immutable observation ID (\texttt{O1}, \texttt{O2}, \dots) and appends the turn to $H_t$ without modifying $S_{v_t}$.

Both \ichniabase{} and \med{} share four retrieval and reading tools (\cref{sec:tools}), with \med{} additionally accessing the curated medical retrieval tool (\cref{sec:specialization}). Specifically, \texttt{search} issues parallel queries over configurable rank windows, whereas \texttt{visit} fetches pages, stores their full text, and uses a dedicated non-thinking summary model to return goal-directed summaries with document identifiers (\texttt{doc\_id}). When exact wording or details are needed, \texttt{find} and \texttt{read} locate and inspect passages in these stored pages directly by \texttt{doc\_id}, keeping $H_t$ compact while leaving raw sources recoverable even after context folding.

\subsection{Proactive research-state management}
\label{sec:state}
\label{sec:folding}

Long-horizon search accumulates noisy observations, tentative hypotheses, and dead ends. Model performance can deteriorate as context grows even within the nominal window, and evidence position affects utilization~\citep{liu2024lost}; simply discarding earlier turns once the window fills bounds length~\citep{iris2026}, but leaves no organized record of verified findings or open questions. Ichnia instead makes state maintenance an explicit agent action via \texttt{commit\_research\_state}: the agent proactively maintains a versioned structured research state $S_{v_t}$ tracking question requirements, candidate answers, grounded evidence, unresolved conflicts, explored directions, and pending checks (\cref{fig:2}; state fields and patch operations in \cref{app:state-schema}).

Rather than rewriting $S_{v_t}$ from scratch on each fold, the agent submits \texttt{base\_version} together with an incremental patch $\Delta_t$ that adds, updates, or removes only changed records while preserving omitted entries automatically---lowering generation overhead and avoiding accidental loss of existing records through omission. The harness merges $\Delta_t$ into the current state, $S_{v_t+1}=\operatorname{Merge}(S_{v_t},\Delta_t)$, and validates the complete merged record (\cref{sec:validation}). Upon passing validation, it commits $S_{v_t+1}$ and folds the visible context:
\begin{equation}
\underbrace{\left(Q,\mathcal{T},S_{v_t},H_t\right)}_{\text{before submission}}
\xrightarrow[\text{validation passes}]{\operatorname{submit}(\Delta_t)}
\underbrace{\left(Q,\mathcal{T},S_{v_t+1}\right)}_{\text{after context folding}}.
\label{eq:context-folding}
\end{equation}
The accepted state replaces $H_t$, while previously fetched pages remain accessible via \texttt{find} and \texttt{read} using document identifiers and locators preserved in $S_{v_t+1}$.

\subsection{State-update validation}
\label{sec:validation}

Condensing a long trajectory into a structured state can introduce fabricated source references, altered quotations, or inconsistent links. Before committing any update, the harness validator checks the complete merged state $S_{v_t+1}$ along three dimensions: (i)~\emph{version and schema integrity}, verifying that \texttt{base\_version} matches $v_t$, the merged record conforms to the schema, and the patch produces a non-trivial change; (ii)~\emph{cross-record consistency}, ensuring that references among requirements, candidates, and evidence resolve and that every requirement marked as supported or contradicted links to valid evidence; and (iii)~\emph{source provenance}, confirming that each evidence entry cites a recorded observation ID (\texttt{O1}, \texttt{O2}, \dots), any quotation matches a contiguous whitespace-normalized span of that observation, and any URL appears in that observation or its originating request.

These checks are fully deterministic, require no auxiliary model, and enforce structural consistency and source traceability. Failed updates are rejected, with validation errors returned as tool feedback.

\section{Medical Specialization}
\label{sec:specialization}

\subsection{Extending search to medicine}
\label{sec:med-scope}

\med{} builds on the search loop, proactive context folding, and verified research state of \ichniabase{} (\cref{sec:agent}). In medicine, deep research spans answering focused biomedical questions, synthesizing structured disease reviews, and reassessing clinical recommendations as new evidence emerges. Although general-purpose biomedical agents have been studied across diverse research tasks~\citep{huang2025biomni}, medical retrieval benchmarks show that answer quality depends strongly on the underlying corpus and retriever~\citep{xiong2024medrag}. Open-web search alone falls short for clinical synthesis, as it cannot reliably surface comprehensive medical literature and lacks structured metadata for evidence grades and guideline versions. Meanwhile, prior training methods centered on short-answer supervision struggle with long-horizon report tasks, which often span multiple disciplines, demand rigorous domain knowledge, and require organizing and verifying many interrelated clinical claims. \med{} addresses both challenges through curated medical literature retrieval and specialized training in long-form evidence synthesis.

\subsection{Curated medical corpus}
\label{sec:med-curation}

To address coverage gaps and retrieval noise in open-web search, we curated a dedicated corpus of medical literature and clinical practice guidelines, annotating each document with standardized publication dates, version lineage, and graded levels of evidence. Alongside web search, \med{} queries this corpus through a dedicated medical retrieval tool that combines lexical and semantic search and ranks results by relevance, recency, and source authority. The agent then inspects full texts using the same tools as \ichniabase{} to examine study methods, findings, and limitations.

Evaluating an agent's ability to synthesize guidelines from primary studies or revise recommendations under historical cutoffs (MedProbeBench and \guideevo{}; \cref{sec:medical-results})---as well as collecting training trajectories from existing reference texts (\cref{sec:med-synthesis})---requires preventing direct access to already-published target documents and future evidence. For these retrospective settings, the retrieval layer applies source and temporal filters before observations reach the agent. Document filters exclude target guidelines and official companion reviews while keeping independent primary studies accessible, and publication-date cutoffs withhold post-cutoff literature in historical revision tasks, keeping every source recorded in the research state admissible and auditable.

\subsection{Reference-guided synthesis}
\label{sec:med-synthesis}

While the data pipeline in \cref{sec:data} targets multi-hop factual questions with short verifiable answers, writing a clinical review requires organizing an open-ended agenda across many interrelated claims. Atomic claims provide a unit for evaluating factual support in long-form text~\citep{min2023factscore}. For each training topic, we extracted atomic claims from authoritative reference texts and verified them independently for clinical scope, quantitative accuracy, and uncertainty. Such scope verification is especially important when study populations or outcomes differ from those in the clinical question~\citep{guyatt2011indirectness}.

End-to-end teacher trajectories were then collected under the same retrieval harness while withholding the reference chapter and its direct sources. Checking these drafts against verified reference claims caught failures that citation checks miss, particularly scope drift across anatomical sites or patient cohorts. Stricter filtering on final reports retained only targets grounded in the teacher's tool observations, and accepted trajectories were split at context-folding boundaries for joint medical fine-tuning (\cref{sec:medical-training}).

\section{Training Data Construction}
\label{sec:data}

\begin{figure}[!t]
\centering\includegraphics[width=\linewidth]{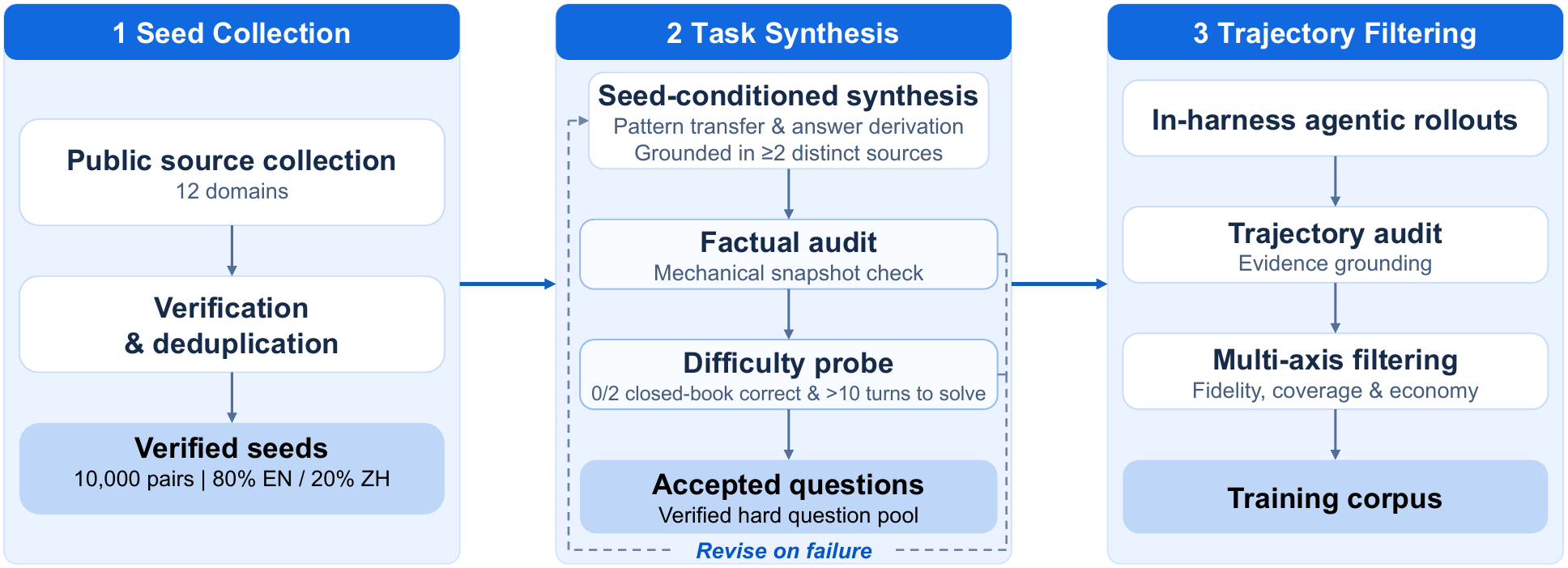}
\caption{\textbf{Data construction pipeline.} Verified and deduplicated seeds guide task synthesis, followed by factual audits and difficulty screening. Agent trajectories are generated within the harness, checked for evidence grounding, and filtered for fidelity, coverage, and economy to form the training corpus.}
\label{fig:pipeline}
\end{figure}

We constructed the training data in three stages comprising seed collection, task synthesis, and trajectory filtering (\cref{fig:pipeline}). The pipeline varied search breadth and depth while screening for factual accuracy, evidence grounding, and search efficiency.

\subsection{Seed collection}
\label{sec:collection}

We collected question--answer pairs from encyclopedic corpora, public quizzes, examination archives, structured records, and domain portals. Eligible answers had to be identifiable entities, dates, quantities, or enumerable sets verifiable from accessible sources with clear temporal references. Post-processing normalized the answers, retained aliases for grading, and deduplicated entries by alias matching and semantic answer identity, while excluding source collections used to construct evaluation benchmarks.

Seed-based generation has also been used to expand instruction datasets~\citep{wang2023selfinstruct}. Here, seeds provided verified answer entities and clue structures for synthesis rather than direct training demonstrations.

\subsection{Task synthesis}
\label{sec:synthesis}

Multi-hop question-answering (QA) datasets link supporting facts across documents~\citep{yang2018hotpotqa,ho2020twowiki}. Our authoring model searched and read sources to construct multi-hop questions through two equally sampled modes, namely \emph{pattern transfer}, which preserves the seed's clue structure while changing the answer entity, and \emph{answer derivation}, which retains the answer entity while constructing a new search path. Each question drew on at least two distinct sources. While the author recorded the reference answer, aliases, URLs, supporting evidence, reasoning, and hashed source snapshots, the solver saw only the question.

A factual audit verified that every clue was supported by its source and that the clues jointly identified a unique answer. This audit also checked supporting quotations against source snapshots and returned unsupported or ambiguous questions for revision.

\paragraph{Difficulty probes}
\label{sec:difficulty}
Compositional questions can admit single-hop shortcuts~\citep{trivedi2022musique}. To screen for such shortcuts, each question had to defeat two closed-book attempts and require more than ten turns to solve with tools. Across two tool-assisted attempts, at least one had to succeed while neither could succeed within ten turns. Failed questions returned for revision to improve retrievability or increase difficulty.

\subsection{Trajectory filtering}
\label{sec:filtering}

We generated multiple trajectories for each admitted question and audited them to select high-quality training data.

\paragraph{Trajectory audit}
\label{sec:audit}
The audit verified tool-call structure, call-return pairing, completion, answer correctness, and whether tool outputs supported key conclusions. The auditor received the reference answer without the author's evidence and rejected correct answers lacking sufficient supporting observations.

\paragraph{Fidelity}
We excluded questions solved by the untuned backbone or questions for which any otherwise admissible trajectory used at most one search call. Filtering also removed trajectories containing answer-key shortcuts, redundant calls, reasoning loops, incomplete answers, or tool-schema violations, retaining the shortest admissible trajectory per question.

\paragraph{Coverage}
A second trajectory remained eligible for retention if its queries and visited sources differed sufficiently from the primary path, subject to turn and token limits. We recovered trajectories with isolated tool-schema errors by masking the affected assistant messages.

\paragraph{Economy}
We selected complete trajectories within a fixed training budget, computing perplexity over scored tokens and comparing values within source and length groups. Query clustering, cluster quotas, and near-duplicate penalties maintained diversity, while process scores penalized redundant tool use. The selection step balanced source, language, trajectory length, segment count, and question complexity.

For long trajectories, the training schedule rotated non-critical segments across epochs without modifying their tokens or loss masks, ensuring that every sample was presented at least once. 
\section{Training Recipe}
\label{sec:training}

\begin{figure}[!t]
\centering\includegraphics[width=\linewidth]{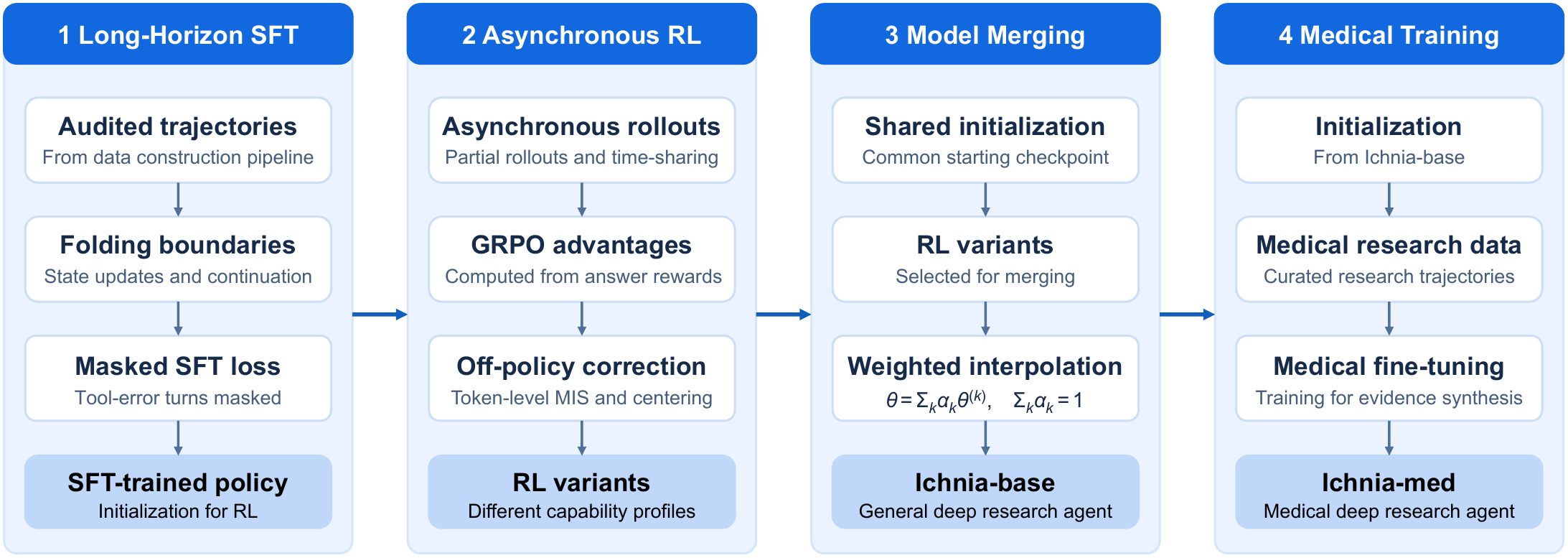}
\caption{\textbf{Training pipeline.} Long-horizon SFT jointly supervises research actions and state updates at context-folding boundaries. Asynchronous RL combines group-relative advantages with token-level off-policy correction to train complementary variants. Weighted parameter interpolation of three variants sharing a common initialization yields \ichniabase{}. Further fine-tuning on curated medical research trajectories produces \med{}.}
\label{fig:training}
\end{figure}

\ichniabase{} is developed through supervised fine-tuning, asynchronous reinforcement learning, and model merging. Continued training on medical research data yields \med{} (\cref{fig:training}).

\subsection{Supervised fine-tuning for long-horizon research}
\label{sec:long-horizon-sft}

Following prior work on training agents from recorded interactions~\citep{zeng2024agenttuning}, we performed full-parameter SFT on the audited trajectories described in \cref{sec:data}, supervising reasoning, tool calls, research-state updates, and final answers. We split trajectories at context-folding boundaries and supervised each research-state update in the same sample as the interactions that led to it (\cref{fig:context-training}). Loss computation covered only assistant outputs, masking abnormal repetitions and malformed tool calls. All trajectories underwent integrity checks, deduplication, and rule-based filtering before training.

\subsection{Asynchronous reinforcement learning}

Reinforcement learning can train models to interleave reasoning with search~\citep{jin2025searchr1}. Research trajectories vary substantially in completion time due to alternating model generation and tool execution. We decoupled rollout from policy updates to reduce synchronization overhead and used group-relative policy optimization with token-level off-policy correction.

\subsubsection{Learning objective and off-policy correction}
\label{sec:rl-objective}

Our RL objective used group-relative policy optimization (GRPO)-style group-relative advantages $A_i$~\citep{shao2024deepseekmath}, computed from completed trajectories with valid final-answer rewards for each question, while excluding incomplete and ungraded trajectories from both reward statistics and training. Because decoupled actors and learners can generate off-policy data~\citep{espeholt2018impala}, we addressed policy lag and training--inference discrepancies through two complementary mechanisms.

\paragraph{Masked importance sampling (MIS)}
For token $y_{i,t}$ generated in rollout context $c_{i,t}$, let $p_{i,t}(v)=\pi_\theta(v\mid c_{i,t})$ be the current training probability and $b_{i,t}(v)$ the behavior probability at sampling time. Each token retains its original behavior probability across weight updates and trajectory resumption. On the behavior support, we define
\begin{equation}
r_{i,t}(v)=\frac{p_{i,t}(v)}{b_{i,t}(v)},\qquad
w_{i,t}(v)=\operatorname{sg}\!\left[r_{i,t}(v)\,\mathbf{1}\{0.2\leq r_{i,t}(v)\leq5\}\right],
\label{eq:rl-mis}
\end{equation}
where $\operatorname{sg}$ denotes stop-gradient. MIS zeros the sampled-token gradient contribution outside this interval rather than clamping the ratio to its endpoints. We replaced the PPO-style clipped surrogate objective with a group-relative policy gradient estimator using masked importance sampling.

\paragraph{Score centering (SC)}
Masking can leave a nonzero mean weighted score under the behavior distribution. We adopted score centering~\citep{marek2026scorecentering} to counteract this drift. Writing $g_{i,t}(v)=\nabla_\theta\log p_{i,t}(v)$, the score-centered update contribution is
\begin{equation}
\widehat g_{i,t}=\operatorname{sg}(A_i)\!\left[w_{i,t}(y_{i,t})g_{i,t}(y_{i,t})-\mathbb{E}_{v\sim b_{i,t}}\!\left[w_{i,t}(v)g_{i,t}(v)\right]\right].
\label{eq:rl-score-centering}
\end{equation}
SC centers token gradients, whereas group-relative advantages normalize trajectory rewards. The centering term may still contribute when MIS masks the sampled-token term.

Following the reference implementation of SC, we approximated the expectation using the sampler's top-$K$ probabilities ($K=128$) without renormalizing the head probabilities, while separately retaining the sampled token's probability, including when it fell outside the head. Our implementation modeled the unrecorded tail as proportional to the current training distribution, rescaling it to the remaining behavior probability mass with numerical safeguards and holding tail coefficients fixed during differentiation. Training probabilities retained full-vocabulary normalization, with update contributions averaged over eligible generated tokens across the batch, while tool observations and padding had no direct loss.

\subsubsection{Asynchronous rollout and training infrastructure}
\label{sec:rl-infrastructure}

\paragraph{Dynamic batching}
Completed trajectories enter a shared buffer and are grouped by question for training within a bounded policy lag. Updates can proceed without waiting for all trajectories in a collection batch to finish.

\paragraph{Partial rollout and resource sharing}
Unfinished trajectories resume across weight updates, retaining their interaction history, tool state, and token-level sampling records. Each token uses its original behavior probability for off-policy correction, allowing a trajectory to span multiple policy versions. Training devices also serve inference when idle, performing memory handoff and weight synchronization between the two modes.

\paragraph{Cache reuse}
Prefix caching can reuse computation across requests with shared prefixes~\citep{zheng2024sglang}. In our system, trajectory-to-server affinity and bounded cache leases enable prefix reuse across tool calls, reducing repeated prefill. Weight updates invalidate existing caches, requiring retained prefixes to be recomputed before generation resumes.

\subsection{Model merging}
RL runs can produce models with task-specific strengths and weaknesses. A single variant may therefore struggle to perform consistently across diverse tasks, including depth- and breadth-oriented search. To combine complementary strengths without additional training, we merged three variants from a shared initialization using weighted parameter averaging~\citep{wortsman2022modelsoups}, computed as
\begin{equation}
\theta_{\mathrm{merged}}=\sum_{k=1}^{n}\alpha_k\theta^{(k)},\qquad
\sum_{k=1}^{n}\alpha_k=1,\quad \alpha_k\geq0,
\label{eq:merge}
\end{equation}
with $n=3$. The resulting \ichniabase{} combines these specializations in a single model without increasing inference cost.

\subsection{Medical training}
\label{sec:medical-training}

To develop the specialized medical research model \med{}, we initialized directly from the merged \ichniabase{} checkpoint and performed continued training on curated biomedical research data. This stage achieved domain specialization by fine-tuning on high-quality medical research trajectories collected across biomedical literature, guideline repositories, and structured knowledge sources under the evidentiary constraints of \cref{sec:specialization}.
These trajectories supervised multi-turn information seeking, query reformulation guided by population, intervention, comparator, outcomes, and study design (PICOS)~\citep{liberati2009prisma}, and structured research-state updates, capturing how a disciplined researcher navigates complex medical corpora. Continued training reinforced grounded citation practices, explicit uncertainty representation, and strict adherence to historical evidence cutoffs without altering the underlying search and tool-use foundation of the base model. The resulting model, \med{}, serves as our dedicated agent for medical deep research.

\section{Experiments}
\label{sec:experiments}

\providecolor{GroupGray}{HTML}{D8DDE3}
\providecolor{TealPale}{HTML}{F1F6FF}
\providecolor{Muted}{HTML}{64748B}
\providecommand{\basemodel}{Qwen3.6-35B-A3B}
\providecommand{\guideevo}{GuideEvo-Bench}
\providecommand{\ichniabase}{Ichnia-base}
\providecommand{\med}{Ichnia-med}
\providecommand{\tabnote}[1]{\vspace{3pt}\begin{minipage}{\linewidth}\footnotesize\color{Muted}#1\end{minipage}}

We evaluated \ichniabase{} and \med{} on general and medical deep research, respectively. General benchmarks cover difficult reasoning, web retrieval, and evidence aggregation. Medical benchmarks assess specialized biomedical knowledge and reasoning, evidence synthesis for clinical guideline development, and evidence-based revision of existing recommendations.

\subsection{Setup}
\label{sec:setup}

\paragraph{Benchmarks and metrics}
Our evaluation suite covered six general deep-research benchmarks and three medical evaluations (\cref{tab:suite} in \cref{app:suite}). Following standard benchmark protocols, DeepSearchQA reports macro F1, WideSearch reports Item F1 Max@4 across four runs, and MedProbeBench reports a composite score combining claim coverage (task success rate, TSR), search effectiveness (SE), factual consistency (FC), and global evaluation (GE). \guideevo{} reports guideline-revision scores on a 0--100 scale. All other benchmarks report accuracy, including \mbox{BrowseComp}, \mbox{BrowseComp-ZH}~\citep{browsecompzh2025}, \mbox{LiveBrowseComp}, and HLE, for which we evaluate the text-only subset.

\paragraph{Reference systems}
We divided the comparison systems in the main tables into compact agents (under 40B total parameters) and larger or higher-compute references. The compact references comprise Apodex-1.0-mini~\citep{apodex2026}, AREX-2~\citep{arex2026}, Aquila-mini~\citep{xyz2026}, and Iris-mini~\citep{iris2026} across both evaluations. For larger or higher-compute references, we evaluated Aquila-pro, Iris-pro, and Apodex-1.0-H on general deep research (\cref{tab:general}), and DeepSeek-V4.1-Flash-1017, Kimi-K3.1-Pro, and GLM-5.3-Flash on medical deep research (\cref{tab:medical}). Parameter counts refer to each model backbone's total and active parameters.

\paragraph{Evaluation protocol}
We evaluate \ichniabase{} and \med{} under the Ichnia research harness with a maximum budget of 300 research turns per task. For comparison baselines, performance numbers are established through two complementary sources:
(1)~\emph{Directly reported scores}: we directly cite official results reported in published papers, technical reports, or public benchmark leaderboards whenever available;
(2)~\emph{Reproduced baselines}: when official results for a benchmark were unavailable in published sources, we either cited verified third-party reproductions (specifically for Apodex-1.0-mini on \mbox{LiveBrowseComp}~\cite{xyz2026}) or reproduced the baseline ourselves using the respective system's own open-source implementation, native research harness, and documented evaluation settings.
For evaluations conducted by us, we used \texttt{gpt-5.6-sol} for model-based grading; externally reported scores retain their original evaluation protocols. To prevent test leakage, we blocked access to benchmark repositories and datasets during search.

\subsection{General deep research}
\label{sec:general-results}

Results on six general deep-research benchmarks appear in \cref{tab:general}. Compared with reference agents with fewer than 40B total parameters, \ichniabase{} achieved the best or joint-best performance across all six benchmarks, including a shared top score on \mbox{BrowseComp-ZH} (84.8\%, tied with Iris-mini). It led the strongest compact reference by 4.1 points on \mbox{BrowseComp}, 10.9 points on HLE, 0.5 points on DeepSearchQA, 3.9 points on \mbox{LiveBrowseComp}, and 2.3 points on WideSearch. Among all systems, \ichniabase{} also outperformed substantially larger frontier references on HLE, \mbox{LiveBrowseComp}, and WideSearch, while closely matching the 397B Apodex-1.0-H on DeepSearchQA (94.3\% vs.\ 94.4\%).

\begin{table}[!htbp]
\centering
\small
\caption{\textbf{General deep research performance (\%).} Params lists total/active parameter counts in billions. BC (\mbox{BrowseComp}), BC-ZH (\mbox{BrowseComp-ZH}), HLE, and LiveBC (\mbox{LiveBrowseComp}) report accuracy; DSQA (DeepSearchQA) reports macro F1, and WideSearch reports Item F1 Max@4. Underlining and boldface indicate the highest scores within each group and across all agents, respectively. $^{*}$ marks reproduced results. HLE scores are reported on the text-only subset unless marked with $^{\dagger}$, which denotes full-set evaluation.}
\label{tab:general}
\setlength{\tabcolsep}{4pt}
\newcommand*{\generaltableleft}[1]{\hspace*{-\tabcolsep}#1}

\begin{tabularx}{\linewidth}{Yccccccc}
\toprule
\generaltableleft{System}
  & Params (B) & BC & BC-ZH & HLE & DSQA & LiveBC
  & \multicolumn{1}{r@{}}{WideSearch} \\
\midrule
\rowcolor{GroupGray}
\multicolumn{8}{l}{\generaltableleft{\textit{Compact agents (under 40B total parameters)}}} \\
\generaltableleft{Apodex-1.0-mini \citep{apodex2026}}
  & 35 / 3 & 71.5 & 80.6 & 46.8 & 82.2 & 32.8$^{*}$
  & \hphantom{$^{*}$}78.0$^{*}$ \\
\generaltableleft{AREX-2 \citep{arex2026}}
  & 27 / 27 & 84.0 & \hphantom{$^{*}$}77.2$^{*}$ & 52.6 & 93.8
  & \hphantom{$^{*}$}53.7$^{*}$ & \hphantom{$^{*}$}81.7$^{*}$ \\
\generaltableleft{Aquila-mini \citep{xyz2026}}
  & 35 / 3 & 78.8 & 82.9 & \hphantom{$^{*}$}51.1$^{\dagger}$
  & 89.5 & 48.7 & 80.8 \\
\generaltableleft{Iris-mini \citep{iris2026}}
  & 35 / 3 & 82.2 & \underline{84.8} & 52.3 & 86.9
  & \hphantom{$^{*}$}51.6$^{*}$ & \hphantom{$^{*}$}59.3$^{*}$ \\
\rowcolor{TealPale}
\generaltableleft{\ichniabase{}}
  & 35 / 3 & \underline{88.1} & \underline{84.8}
  & \textbf{\underline{63.5}} & \underline{94.3}
  & \textbf{\underline{57.6}} & \textbf{\underline{84.0}} \\
\addlinespace
\rowcolor{GroupGray}
\multicolumn{8}{l}{\generaltableleft{\textit{Larger or higher-compute references}}} \\
\generaltableleft{Aquila-pro}
  & 397 / 17 & 84.8 & \textbf{\underline{85.1}}
  & \hphantom{$^{*}$}53.3$^{\dagger}$ & 92.5
  & \underline{53.7} & \underline{81.2} \\
\generaltableleft{Iris-pro}
  & 397 / 17 & 88.6 & \textbf{\underline{85.1}} & 56.4 & 92.9
  & \hphantom{$^{*}$}\underline{53.7$^{*}$}
  & \hphantom{$^{*}$}79.8$^{*}$ \\
\generaltableleft{Apodex-1.0-H}
  & 397 / 17 & \textbf{\underline{90.3}} & 84.1 & \underline{60.8}
  & \textbf{\underline{94.4}} & -- & -- \\
\bottomrule
\end{tabularx}

\end{table}

\paragraph{Depth-oriented benchmarks}
\mbox{BrowseComp}, \mbox{BrowseComp-ZH}, and \mbox{LiveBrowseComp} evaluate multi-hop information retrieval across heterogeneous sources, where success depends on resolving interdependent constraints over long retrieval horizons. The key challenges include maintaining intermediate research state, disambiguating plausible candidates, and adapting to evolving information.
Ichnia-base addresses these challenges by tracking intermediate entities, candidate answers, and unresolved constraints throughout the research process. Rather than relying on isolated snippets, it cross-verifies interdependent clues, such as temporal relationships, institutional affiliations, and historical events, across multiple sources. Maintaining this explicit state helps preserve dependencies across retrieval steps, while cross-source verification helps eliminate candidates that satisfy only part of the constraints. For \mbox{LiveBrowseComp}, this requires checking the freshness and consistency of retrieved information.

\paragraph{Breadth-oriented benchmarks}

DeepSearchQA and WideSearch assess comprehensive information retrieval, requiring agents to identify relevant entities, collect their associated attributes, and organize evidence into structured answer sets. The main challenges lie in achieving high entity and attribute coverage, preserving entity–attribute associations, and avoiding omissions or inclusion errors. Ichnia-base addresses these challenges through systematic candidate expansion, attribute extraction, and inclusion-rule filtering, supporting comprehensive and schema-consistent information aggregation.

\paragraph{Depth-and-breadth benchmarks}
The text-only subset of HLE combines expert-level academic knowledge with multi-step reasoning and precise technical verification. Solving these problems requires not only constructing coherent reasoning chains, but also validating intermediate assumptions, derivations, and conclusions against relevant evidence. Ichnia-base combines multi-step deduction with independent evidence verification. The reasoning process establishes intermediate results and develops candidate solutions, while external verification audits derivation steps, examines boundary conditions, and checks hypothesis consistency. This interaction is particularly important for expert-level problems, where subtle technical assumptions or overlooked constraints can invalidate an otherwise plausible solution.

\subsection{Medical deep research}
\label{sec:medical-results}

The medical suite evaluates three complementary capabilities: biomedical question answering, structured clinical evidence synthesis, and evidence-driven guideline revision (\cref{tab:medical}). \med{} achieved 52.7\% accuracy on HLE Biology/Medicine, ranking second overall behind Kimi-K3.1-Pro (55.9\%). On MedProbeBench, it scored 52.4, ranking second overall behind DeepSeek-V4.1-Flash-1017 (55.2) and ahead of Kimi-K3.1-Pro (52.2). On \guideevo{}, it achieved 20.8, leading all compact agents and outperforming larger references including DeepSeek-V4.1-Flash-1017 (18.9) and GLM-5.3-Flash (14.7). Thus, \med{} ranked first among compact agents across all three medical benchmarks while remaining competitive with models an order of magnitude larger.

\begin{table}[!htbp]
\centering
\small

\caption{\textbf{Medical deep research performance.} Params lists total/active parameter counts in billions. \mbox{HLE Biology/Medicine} reports accuracy (\%); MedProbeBench reports composite scores, while GuideEvo-Bench reports guideline-revision scores, both on a 0--100 scale. Underlining and boldface indicate the highest scores within each group and across all agents, respectively. All models were evaluated by us.}
\label{tab:medical}
\setlength{\tabcolsep}{4pt}
\newcommand*{\medtableleft}[1]{\hspace*{-\tabcolsep}#1}

\begin{tabularx}{\linewidth}{Ycccc}
\toprule
\medtableleft{System}
  & Params (B)
  & HLE Biology/Medicine
  & MedProbeBench
  & \multicolumn{1}{r@{}}{\guideevo{}} \\
\midrule
\rowcolor{GroupGray}
\multicolumn{5}{l}{\medtableleft{\textit{Compact agents (under 40B total parameters)}}} \\
\medtableleft{Apodex-1.0-mini}
  & 35 / 3  & 31.1 & 40.8 & 11.4 \\
\medtableleft{AREX-2}
  & 27 / 27 & 38.3 & 39.6 & 13.8 \\
\medtableleft{Aquila-mini}
  & 35 / 3  & 40.1 & 20.5 & 10.2 \\
\medtableleft{Iris-mini}
  & 35 / 3  & 34.7 & 13.6 & 14.6 \\
\rowcolor{TealPale}
\medtableleft{\med{}}
  & 35 / 3
  & \underline{52.7}\hphantom{}
  & \underline{52.4}
  & \underline{20.8}\hphantom{} \\
\addlinespace
\rowcolor{GroupGray}
\multicolumn{5}{l}{\medtableleft{\textit{Larger or higher-compute references}}} \\
\medtableleft{DeepSeek-V4.1-Flash-1017}
  & 552 / --
  & 44.6
  & \textbf{\underline{55.2}}
  & 18.9 \\
\medtableleft{Kimi-K3.1-Pro}
  & 2800 / 104
  & \textbf{\underline{55.9}}
  & 52.2
  & \textbf{\underline{30.5}} \\
\medtableleft{GLM-5.3-Flash}
  & 320 / 18 & 36.5 & 41.9 & 14.7 \\
\bottomrule
\end{tabularx}

\end{table}

\paragraph{HLE Biology/Medicine}
This subset evaluates tool-assisted reasoning on specialized biology and medicine questions, requiring familiarity with biomedical terminology and mechanisms, accurate interpretation of technical concepts, and discrimination between closely related clinical and biological facts. Reliable biomedical knowledge and reasoning provide a foundation for more complex medical research tasks, including clinical evidence synthesis and guideline revision. \med{} demonstrated a substantial advantage over other compact agents and also surpassed several larger references. Its performance highlights strong capabilities in specialized biomedical reasoning, providing a knowledge foundation for the more demanding tasks evaluated by MedProbeBench and \guideevo{}.

\paragraph{MedProbeBench}
MedProbeBench evaluates guideline-oriented evidence synthesis, requiring agents to retrieve reliable clinical evidence and synthesize it into structured oncology guideline reports covering relevant clinical claims. Beyond retrieving supporting literature, the task requires accurately representing the strength and specificity of available evidence without introducing unsupported clinical assertions.
The component breakdown in \cref{app:medprobe-components} (\cref{tab:medprobe-components}) provides further insight into \med{}'s performance. \med{} led all compact agents across every component, and its strongest results were in factual consistency (FC, 91.7) and global evaluation (GE, 77.2), substantially exceeding the corresponding scores of AREX-2 (59.0 and 61.2) and Apodex-1.0-mini (48.4 and 68.6). Compared with the larger references, \med{} achieved the highest GE score overall---ahead of DeepSeek-V4.1-Flash-1017 (75.6), Kimi-K3.1-Pro (72.5), and GLM-5.3-Flash (62.8)---and ranked second in FC behind Kimi-K3.1-Pro (95.3), outperforming both DeepSeek-V4.1-Flash-1017 (89.5) and GLM-5.3-Flash (60.1). \med{} more consistently acknowledges evidence gaps, retaining broader diagnostic categories rather than inferring unsupported subtypes. In contrast, some baseline agents introduce plausible but unverified clinical assertions or fabricate fine-grained diagnostic codes when the literature lacks sufficient specificity. This distinction highlights the importance of evidence-calibrated reporting, where factual consistency depends not only on retrieving relevant evidence but also on respecting its limits. On the remaining components, \med{} achieved a task success rate (claim coverage, TSR) of 22.0 and search effectiveness (SE) of 44.8, leading all compact agents on both metrics while trailing DeepSeek-V4.1-Flash-1017 (29.8 and 47.5), which accounts for the gap in composite score.

\paragraph{\guideevo{}}

\guideevo{} evaluates evidence-driven clinical guideline revision, requiring agents to retrieve eligible pre-cutoff studies, reassess earlier guidance, and determine whether to retain, revise, withdraw, or add recommendations 
(\cref{sec:guideevo}). Unlike conventional medical question answering or evidence synthesis, the task requires translating heterogeneous clinical findings into precise recommendation-level decisions, including appropriate population scoping and the splitting or merging of existing recommendations.
\med{} applies temporal and source filtering to maintain evidence eligibility and restricts proposed revisions to populations supported by the retrieved studies. It also needs to map new clinical evidence to existing recommendations and distinguish between changes that warrant revision and those that support retaining current guidance. However, substantial challenges remain in recommendation-level decision making, particularly in accurately resolving fine-grained recommendation merges and subtle negative indications. These errors highlight the difficulty of translating evidence into consistent, appropriately scoped clinical actions, especially when multiple related recommendations must be reconciled. Given the dominant weight assigned to version decisions in \guideevo{}, improving this recommendation-level reasoning remains particularly important.

\FloatBarrier

\subsection{Behavioral analysis}
\label{sec:behavioral-analysis}

To better understand Ichnia's behavior across the evaluated benchmarks, we analyzed execution traces to examine how the agent conducts evidence-grounded searches, adapts its retrieval strategies, and maintains research state throughout long-horizon tasks. The analysis reveals three complementary behavioral mechanisms underlying these design principles.

\paragraph{Active constraint auditing and error recovery}

A common failure mode in autonomous research agents is superficial plausibility, where systems fixate on candidates that appear relevant but violate subtle constraints, leading to unproductive search loops. In the base model's traces, mismatched hypotheses triggered up to 147 and 224 repeated search attempts. Ichnia instead exhibits disciplined hypothesis testing and active error recovery. Rather than relying on surface-level matches, it uses \texttt{find} and \texttt{read} to inspect fine-grained criteria in primary-source tables, definitions, and scholarly repositories.
For example, in a DeepSearchQA task requiring cities to rank among the five most populous while having median home prices above \$200,000, Ichnia cross-checked census data and eliminated candidates that failed either condition. In an HLE mathematics task, it rejected an incorrect OEIS sequence hypothesis (A002464) after checking its definition, switched to A007631, and found the answer in nine search attempts. These behaviors illustrate how Ichnia verifies candidate hypotheses against precise task constraints and changes direction when evidence contradicts its assumptions, avoiding prolonged unproductive searches.

\paragraph{Task-adaptive search strategies}
\label{sec:trace-analysis}

\begin{figure}[!t]
\centering
\begingroup
\definecolor{SearchColor}{HTML}{1268DF}
\definecolor{ReadColor}{HTML}{EAF3FF}
\definecolor{Ink}{HTML}{0F1F38}
\definecolor{Muted}{HTML}{64748B}
\definecolor{Rule}{HTML}{CBD5E1}

\ifPDFTeX
  \pdfmapline{+f5arialr ArialMT "FfiveArialEncoding ReEncodeFont" <assets/f5arial.enc <assets/f5arialr.ttf}
  \pdfmapline{+f5arialb Arial-BoldMT "FfiveArialEncoding ReEncodeFont" <assets/f5arial.enc <assets/f5arialb.ttf}
  \pdfmapline{+f5arialc Arial-Black "FfiveArialEncoding ReEncodeFont" <assets/f5arial.enc <assets/f5arialc.ttf}
  \DeclareFontFamily{T1}{ToolUseArial}{}
  \DeclareFontShape{T1}{ToolUseArial}{m}{n}{<-> assets/f5arialr}{}
  \DeclareFontShape{T1}{ToolUseArial}{b}{n}{<-> assets/f5arialb}{}
  \DeclareFontShape{T1}{ToolUseArial}{c}{n}{<-> assets/f5arialc}{}
  \def\toolArial#1{\usefont{T1}{ToolUseArial}{#1}{n}}
\else
  \DeclareFontFamily{TU}{ToolUseArial}{}
  \DeclareFontShape{TU}{ToolUseArial}{m}{n}{<-> "Arial"}{}
  \DeclareFontShape{TU}{ToolUseArial}{c}{n}{<-> "Arial Black"}{}
  \def\toolArial#1{\usefont{TU}{ToolUseArial}{#1}{n}}
\fi

\resizebox{0.8\linewidth}{!}{%
\begin{tikzpicture}[
  x=1mm, y=1mm,
  every node/.style={font=\fontsize{6.5}{7.8}\toolArial{m}, inner sep=0pt},
  cat header/.style={text=Ink, anchor=west, font=\fontsize{6.5}{7.8}\toolArial{b}},
  tool label/.style={text=Ink, anchor=west},
  tool tick/.style={text=Muted, anchor=north}
]
  \node[cat header] at (0,52) {Depth-Oriented Benchmarks};
  \node[cat header] at (0,27) {Breadth-Oriented Benchmarks};
  \node[cat header] at (0,8)  {Depth-and-Breadth Benchmarks};

  \foreach \bench/\searchshare/\readshare/\ypos in {
    \mbox{BrowseComp}/70.5/29.5/46.5,
    \mbox{BrowseComp-ZH}/74.2/25.8/40.5,
    \mbox{LiveBrowseComp}/75.4/24.6/34.5,
    WideSearch/49.2/50.8/21.5,
    DeepSearchQA/39.2/60.8/15.5,
    {HLE (Text Only)}/60.1/39.9/2.5%
  } {
    \node[tool label] at (0,\ypos) {\bench};
    \fill[SearchColor]
      (32,{\ypos-1.9}) rectangle ({32+\searchshare},{\ypos+1.9});
    \fill[ReadColor]
      ({32+\searchshare},{\ypos-1.9}) rectangle (132,{\ypos+1.9});
    \node[text=white]
      at ({32+\searchshare/2},\ypos) {\searchshare\%};
    \node[text=Ink]
      at ({32+\searchshare+\readshare/2},\ypos) {\readshare\%};
  }

  \draw[Rule, line width=.4pt] (32,-2) -- (132,-2);
  \foreach \tick in {0,25,50,75,100} {
    \draw[Rule, line width=.4pt] ({32+\tick},-2) -- ({32+\tick},-3);
    \node[tool tick] at ({32+\tick},-3.6) {\tick\%};
  }

  \begin{scope}[shift={(46,-11.5)}]
    \fill[SearchColor] (0,0) rectangle (10,2.5);
    \node[tool label] at (12,1.25) {Exploration};
    \fill[ReadColor] (42,0) rectangle (52,2.5);
    \node[tool label] at (54,1.25) {Exploitation};
  \end{scope}
\end{tikzpicture}%
}
\endgroup
\caption{\textbf{Exploration and exploitation across general benchmarks.} Bars show the proportion of \ichniabase{}'s tool calls devoted to exploration (\texttt{search}) and exploitation (webpage inspection via \texttt{visit}, \texttt{find}, and \texttt{read}). Search predominates on depth-oriented benchmarks, while source inspection is more frequent on breadth-oriented benchmarks. Text-only HLE shows an intermediate balance.}
\label{fig:general-tool-use}
\end{figure}
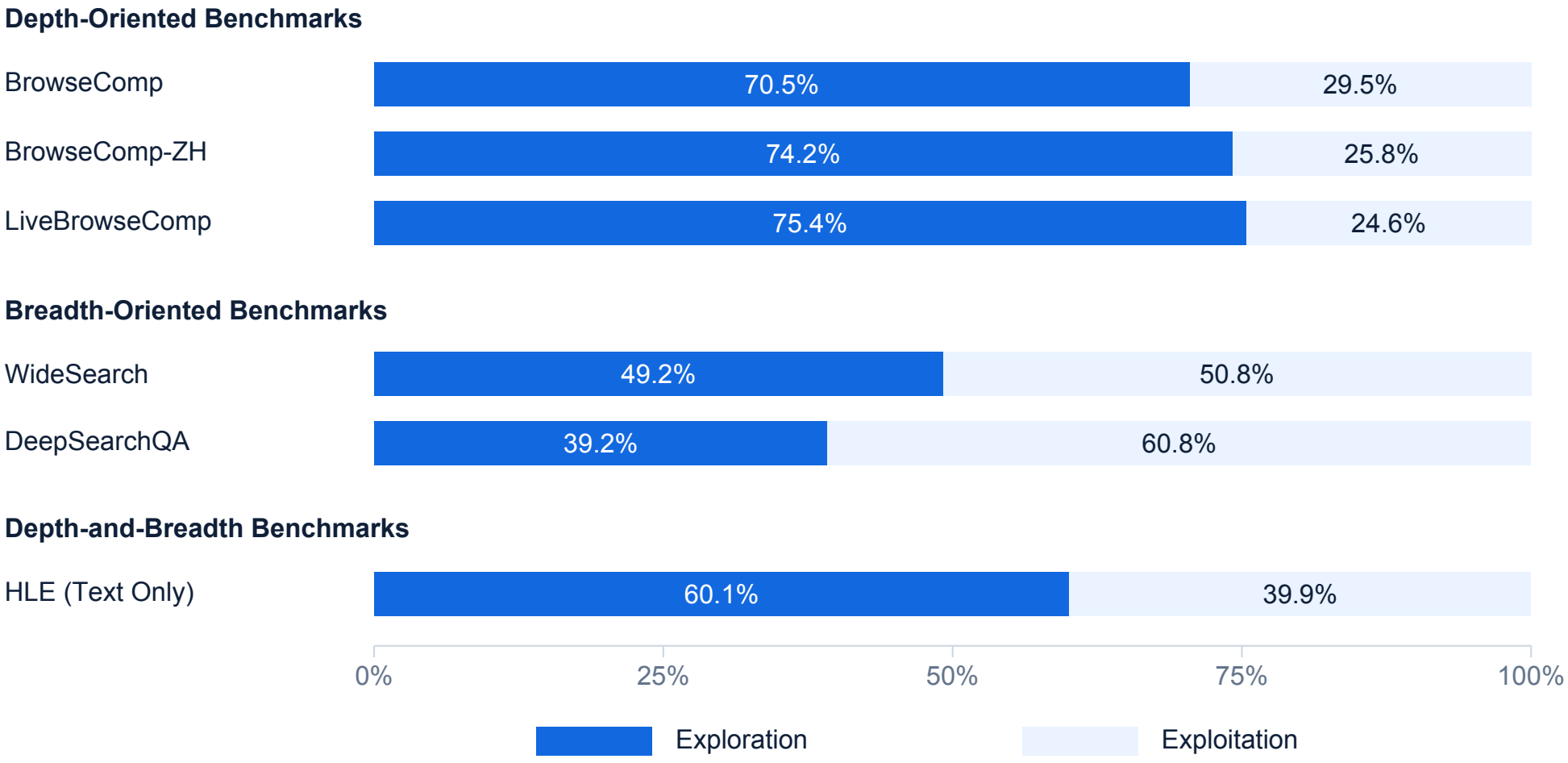

Ichnia adapts its exploration and exploitation strategies to the information structure of each task rather than applying a uniform policy. As shown in \cref{fig:general-tool-use}, execution traces across the general benchmarks reveal distinct distributions between exploration (open-ended search via \texttt{search}) and exploitation (in-depth webpage inspection via \texttt{visit}, \texttt{find}, and \texttt{read}).
For depth-oriented benchmarks, exploration accounted for 70.5--75.4\% of tool requests. This emphasis on search is consistent with the need to discover candidate entities and retrieve scattered clues across heterogeneous sources before resolving their interdependencies. 
For breadth-oriented benchmarks, Ichnia shifted more of its interaction budget toward source inspection, with exploitation accounting for 50.8--60.8\% of tool requests. This emphasis on deeper reading supports comprehensive attribute extraction and evidence aggregation. For depth-and-breadth tasks, Ichnia maintained an intermediate profile (60.1\% exploration vs.\ 39.9\% exploitation), combining targeted technical searches with focused source inspection to verify formal reasoning steps and conditions of validity.
These patterns show that Ichnia adapts its strategy to task demands, balancing exploration, evidence aggregation, and technical verification.

\paragraph{Structured research-state maintenance and validation}

Ichnia maintains a structured research state to track intermediate conclusions, evidence, and unresolved questions throughout long-horizon tasks. Its mechanical validator enforces structural consistency and source traceability by checking proposed updates against recorded tool outputs before commitment.
Structured state supervision further improves the agent's ability to interact with this validation framework. Across evaluation rollouts, the proportion of state commit attempts rejected by the mechanical validator decreased from 78.2\% in the base model (\mbox{Qwen3.6-35B-A3B}, prior to structured state supervision) to 53.2\% in \ichniabase{}. Redundant commit requests also decreased by 38\%, from 6.31 to 3.92 attempts per task. In medical deep research, \med{} additionally exhibited higher first-pass commit acceptance and less reference drift over the base model across multi-turn medical research episodes.
These behavioral patterns are consistent with \med{}'s strong factual consistency on MedProbeBench (\cref{tab:medprobe-components}), suggesting that structured state maintenance supports more reliable evidence tracking and preserves the provenance of intermediate conclusions.

\FloatBarrier

\section{Discussion}
\label{sec:discussion}

We developed Ichnia, a family of compact agents for general and medical deep research. Both agents combine training on multi-hop research tasks with a structured research state that preserves evidence and open questions across context compression. Ichnia-med builds on this foundation with dedicated medical literature retrieval and training in evidence synthesis. Among the compact agents evaluated, Ichnia-base ranked first or joint first on all six general benchmarks, and Ichnia-med ranked first on both medical evidence synthesis tasks. On each medical task, Ichnia-med also outperformed two of the three larger open-weight models. Execution traces showed that Ichnia adjusted the balance between searching and reading across tasks and changed course when evidence contradicted a working assumption. These findings show that compact agents can sustain multi-step investigations while keeping the evidence behind their conclusions available for review. In medicine, such a record could help experts assess which findings support a recommendation and whether new evidence warrants revising it.

To improve Ichnia’s search performance and its ability to interpret the medical literature, we plan to test whether larger backbones offer gains on harder research tasks, expand and organize the medical corpus for more targeted retrieval, and refine training so that agents can adapt their search strategies as an investigation unfolds. Extracting recommendations from clinical guidelines and claims from research articles as structured records and indexing them by topic could help Ichnia-med retrieve related findings and guidance together. Within the current training pipeline, more stable reinforcement learning could sustain gains across training rounds~\citep{yu2025dapo,dong2026probing}. More varied synthetic multi-hop tasks and trajectory selection based on search quality and evidential support could help agents learn when to reformulate a query or pursue a different source. AI4AI could guide training changes through failure analysis~\citep{xyz2026}, while recursive self-improvement could use verified trajectories from one model to train the next~\citep{geng-etal-2026-deepsearch,lee2026recursive}. By pursuing these directions and openly releasing Ichnia-base and selected training data, we aim to provide a shared foundation for building better medical deep research agents that help researchers interpret new findings in light of prior studies and clinicians identify guidance relevant to their patients.
\FloatBarrier
\bibliographystyle{unsrtnat}
\renewcommand{\bibsection}{\section*{\refname}\phantomsection\addcontentsline{toc}{section}{\refname}}
\bibliography{references}
\clearpage
\appendix
\IchniaAppendixRefs

\section{Supplementary Methods}
\label{app:supplementary-methods}

\subsection{Evaluation benchmarks and metrics}
\label{app:suite}

Our evaluation covers nine benchmarks across general and medical deep research, spanning diverse retrieval, information synthesis, and evidence-based reasoning tasks. Table~\ref{tab:suite} provides an overview of the benchmarks, metrics, and tasks.

\begin{table}[!htbp]
\centering
\small
\caption{\textbf{Evaluation benchmarks, metrics, and tasks.} HLE evaluations use text-only questions with tool access unless otherwise marked. HLE Biology/Medicine comprises 222 questions in the biology and medicine categories.}
\label{tab:suite}
\setlength{\tabcolsep}{4pt}
\newcommand*{\suitetableleft}[1]{\hspace*{-\tabcolsep}#1}

\begin{tabularx}{\linewidth}{
  >{\raggedright\arraybackslash}p{35mm}
  >{\centering\arraybackslash}p{37mm}
  Y
}
\toprule
\suitetableleft{Benchmark} & Metric & \multicolumn{1}{l@{}}{Task} \\
\midrule
\rowcolor{GroupGray}
\multicolumn{3}{l}{\suitetableleft{\textit{General deep research}}} \\
\suitetableleft{BrowseComp}
  & Accuracy
  & Web search for hard-to-find factual answers. \\
\suitetableleft{BrowseComp-ZH}
  & Accuracy
  & Chinese-language web search for hard-to-find facts. \\
\suitetableleft{HLE}
  & Accuracy
  & Expert-level academic question answering. \\
\suitetableleft{DeepSearchQA}
  & Macro F1
  & Retrieval of comprehensive factual answer sets. \\
\suitetableleft{LiveBrowseComp}
  & Accuracy
  & Web search for recent, time-sensitive facts. \\
\suitetableleft{WideSearch}
  & Item F1 Max@4
  & Retrieval of items and their attributes. \\
\addlinespace
\rowcolor{GroupGray}
\multicolumn{3}{l}{\suitetableleft{\textit{Medical deep research}}} \\
\suitetableleft{HLE Biology/Medicine}
  & Accuracy
  & Biomedical questions from text-only HLE. \\
\suitetableleft{MedProbeBench}
  & Weighted score (0--100)
  & Guideline-oriented oncology report synthesis. \\
\suitetableleft{\guideevo{}}
  & Average score (0--100)
  & Evidence-based revision of clinical recommendations. \\
\bottomrule
\end{tabularx}

\vspace{2pt}
\end{table}

\subsection{Tool suite}
\label{sec:tools}
Both \ichniabase{} and \med{} share four core web retrieval and inspection tools. Retrieved pages are stored so the agent can recover evidence directly from source text.

\paragraph{Search}
\texttt{search} discovers pages and candidate answers through up to ten concurrent queries:
\begin{equation}
    a_t=\texttt{search}([q_{t,1},\ldots,q_{t,m}],\texttt{min},\texttt{max}),
    \qquad 1\leq m\leq10.
\label{eq:search-action}
\end{equation}
Each query uses the same inclusive, 1-based rank window $[\texttt{min},\texttt{max}]$, covering at most 50 results and defaulting to ranks 1--10. Results contain titles, URLs, and snippets grouped by query. The agent can inspect later ranks or reformulate queries. Supported backends are Serper\footnote{Serper: \url{https://serper.dev/}.} and Jina Search\footnote{Jina Search: \url{https://jina.ai/}.}, whose responses are normalized into a common observation format $o_t$.

\paragraph{Visit}
\texttt{visit} processes up to ten URL--reading-goal pairs concurrently:
\begin{equation}
    a_t=\texttt{visit}([(v_{t,1},g_{t,1}),\ldots,(v_{t,m},g_{t,m})]),
    \qquad 1\leq m\leq10,
\label{eq:visit-action}
\end{equation}
where $v_{t,j}$ is a URL and $g_{t,j}$ its reading goal. Jina Reader\footnote{Jina Reader: \url{https://jina.ai/reader/}.} retrieves and stores page text; a summary model\footnote{We use Qwen3.6-35B-A3B as the summary model.} extracts goal-relevant content. Each result returns the summary and document metadata: \texttt{doc\_id}, URL, line count, and truncation flag. The stored source remains available for checking the summary and recovering details.

Each URL is processed according to its own goal, so a batch can investigate several aspects of the question. The summary guides reading, while the document reference provides a route back to the original passages.

\paragraph{Find}
\texttt{find} locates text within a stored document:
\begin{equation}
    a_t=\texttt{find}(\texttt{doc\_id},\texttt{text}).
\label{eq:find-action}
\end{equation}
The document identifier is returned by \texttt{visit}. The tool performs case-insensitive literal matching and returns matching line numbers and surrounding text, with optional pagination for multiple matches.

\paragraph{Read}
\texttt{read} retrieves a passage from the document identified by \texttt{doc\_id}:
\begin{equation}
    a_t=\texttt{read}(\texttt{doc\_id},\texttt{start\_line},\texttt{num\_lines}),
\label{eq:read-action}
\end{equation}
returning source text, line numbers, and URL. Alternatively, \texttt{full=true} requests the full document, provided it is untruncated and fits the available context after reserving output space; otherwise, the tool asks for a smaller range. Both \texttt{find} and \texttt{read} access stored text directly without a summary model.

\subsection{Research-state schema and patch semantics}
\label{app:state-schema}

\Cref{tab:state-overview} summarizes the nine fields of the Ichnia research state $S_{v_t}$ and the incremental patch operations accepted by \texttt{commit\_research\_state}. Fields omitted from a patch persist unchanged, and deletion must be explicit. In addition to agent-initiated folds, a context-length safeguard mandates a state commit at 192K tokens within a 256K context window before research continues; folding does not reset the remaining turn budget.

\begin{table}[!htbp]
\centering\small
\caption{\textbf{Research-state fields and incremental patch semantics.} Identifier-keyed tables preserve cross-references across folds; value lists and scalars track active research progress.}
\label{tab:state-overview}
\begin{tabularx}{\linewidth}{@{}>{\raggedright\arraybackslash}p{35mm}Y>{\raggedright\arraybackslash}p{33mm}@{}}
\toprule
Field group & Tracked information & Patch operations \\
\midrule
\texttt{requirements} & Question conditions, verification status, and linked evidence IDs. & \texttt{add}/\texttt{update}/\texttt{delete} \\
\texttt{candidates} & Leading, alternative, and rejected answers with supporting, contradicting, and unmet items. & \texttt{add}/\texttt{update}/\texttt{delete} \\
\texttt{evidence} & Grounded claims with observation ID, URL, document locator, verbatim quote, and kind. & \texttt{add}/\texttt{update}/\texttt{delete} \\
\texttt{conflicts}, \texttt{investigated}, \texttt{next\_checks}, \texttt{blockers} & Unresolved contradictions, explored directions and revisit criteria, planned checks, and active blockers. & \texttt{add}/\texttt{remove} \\
\texttt{answer\_status}, \texttt{draft\_answer} & Readiness flag and current working answer. & \texttt{set} \\
\bottomrule
\end{tabularx}
\end{table}

\subsection{Training context management}
\label{app:context-training}

\begin{figure}[!t]
\centering
\includegraphics[width=\linewidth]{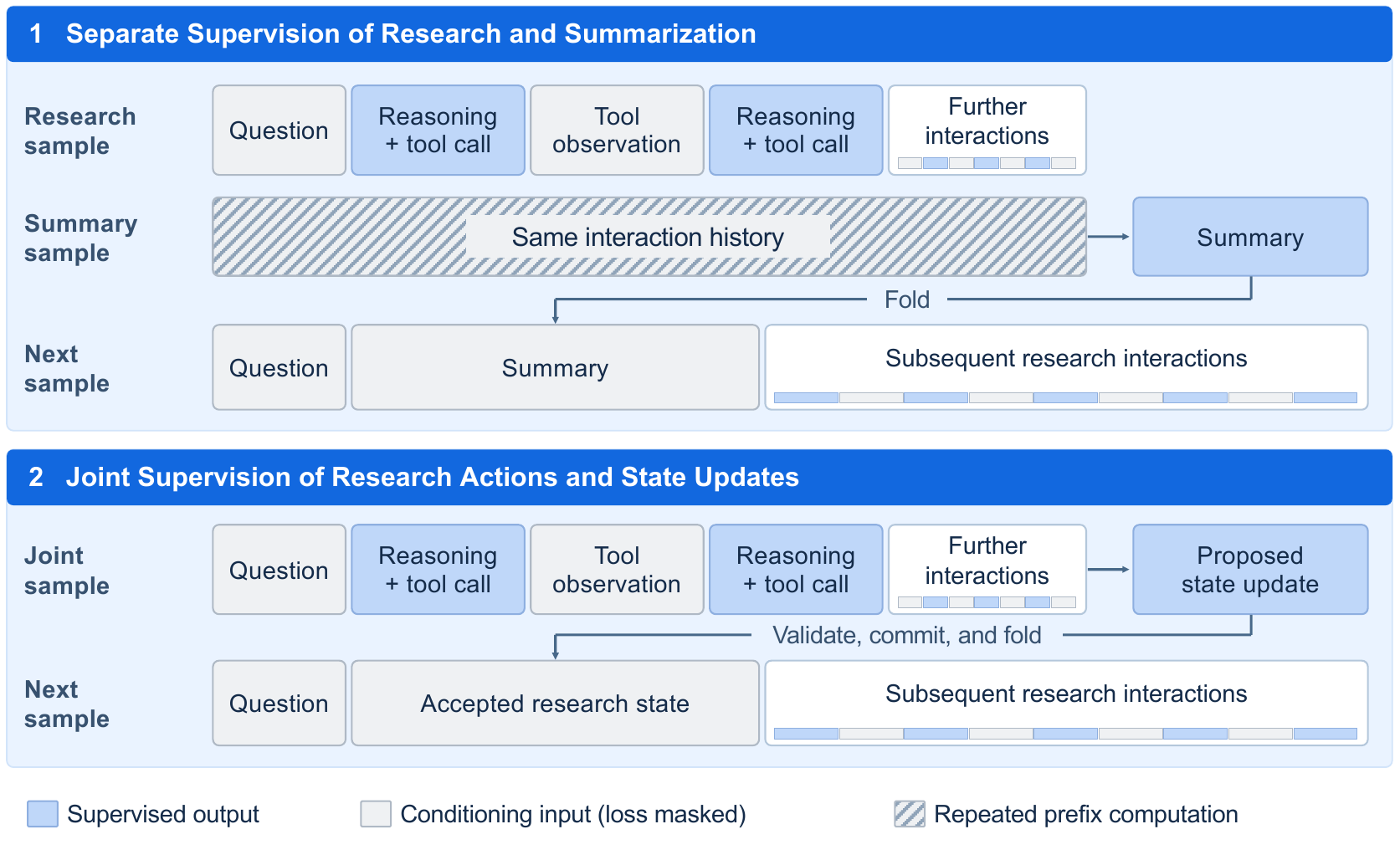}
\caption{\textbf{Training context management at folding boundaries.}
(1) Separate supervision reprocesses the research history to train summarization.
(2) Ichnia jointly supervises research actions and state updates. After validation, commitment, and folding, the accepted state conditions the next sample.
Blue denotes supervised outputs, gray denotes loss-masked inputs, and hatching marks repeated prefix computation.}
\label{fig:context-training}
\end{figure}

We split the audited research trajectories described in \cref{sec:data} into training samples at context-folding boundaries. Each sample ending at a fold contains the proposed state update $\Delta_t$ and the reasoning, tool calls, and observations that led to it. If the merged state passes validation, the harness commits it and folds the context. The next sample begins with the original question and the accepted research state $S_{v_t+1}$, from which the agent continues its investigation.

As shown in \cref{fig:context-training}, training a summary in a separate sample requires processing the same interaction history a second time as a loss-masked prefix. Ichnia supervises the state update alongside reasoning and tool calls in the same research sample, avoiding this second pass over the history.

\FloatBarrier

\Needspace{8\baselineskip}
\section{Supplementary Results}
\label{app:supplementary-results}

\subsection{MedProbeBench component scores}
\label{app:medprobe-components}

\Cref{tab:medprobe-components} expands the composite scores in \cref{tab:medical} across claim coverage (task success rate, TSR), search effectiveness (SE), factual consistency (FC), and global evaluation (GE).

\begin{table}[!htbp]
\centering
\small
\caption{\textbf{MedProbeBench component and composite scores.} All scores are on a 0--100 scale. TSR denotes task success rate (claim coverage); SE, search effectiveness; FC, factual consistency; and GE, global evaluation. The composite score weights TSR (40\%), SE (15\%), FC (15\%), and GE (30\%). Bold marks the highest score in each column.}
\label{tab:medprobe-components}
\setlength{\tabcolsep}{0pt}

\begin{tabularx}{\linewidth}{
  l
  *{4}{>{\centering\arraybackslash}X}
  >{\centering\arraybackslash}X
}
\toprule
System & TSR & SE & FC & GE & Composite \\
\midrule
DeepSeek-V4.1-Flash-1017
  & \textbf{29.83} & 47.54 & 89.53 & 75.62 & \textbf{55.18} \\
\rowcolor{TealPale}
\med{}
  & 21.95 & 44.79 & 91.73 & \textbf{77.24} & 52.43 \\
Kimi-K3.1-Pro
  & 21.21 & \textbf{51.17} & \textbf{95.26} & 72.53 & 52.21 \\
GLM-5.3-Flash
  & 20.24 & 39.36 & 60.13 & 62.80 & 41.86 \\
Apodex-1.0-mini
  & 20.59 & 31.63 & 48.36 & 68.56 & 40.80 \\
AREX-2
  & 18.43 & 33.69 & 58.98 & 61.18 & 39.63 \\
\basemodel{}
  & 19.70 & 35.56 & 35.95 & 65.51 & 38.26 \\
Aquila-mini
  & 13.12 & 8.04 & 7.91 & 42.90 & 20.51 \\
Iris-mini
  & 8.99 & 3.55 & 16.99 & 23.06 & 13.60 \\
\bottomrule
\end{tabularx}
\end{table}
\FloatBarrier

\subsection{Additional frontier model references}
\label{app:guideevo-baselines}

Additional GuideEvo-Bench results are presented in \cref{tab:guideevo-additional}, complementing those in \cref{tab:medical}.

\begin{table}[!htbp]
\centering
\small
\captionsetup{
  width=\linewidth,
  justification=justified,
  singlelinecheck=false,
  labelfont=bf,
  textfont=normalfont
}
\caption{\textbf{Additional results on GuideEvo-Bench.}
Scores are reported on a 0--100 scale; higher is better.
\mbox{Qwen3.6-35B-A3B} is the untuned backbone of Ichnia.}
\label{tab:guideevo-additional}
\begin{tabular*}{0.65\linewidth}{@{\extracolsep{\fill}}lr@{}}
\toprule
Model & Score \\
\midrule
GPT-6.1 Sol       & 32.45 \\
Gemini 4 Argon   & 31.71 \\
GPT-6 Astra      & 30.91 \\
Claude Opus 5.5  & 29.46 \\
Qwen 3.8 Max 0902 & 24.98 \\
Qwen3.6-35B-A3B  & 10.52 \\
\bottomrule
\end{tabular*}
\end{table}

\FloatBarrier

\section{\guideevo{}: Task and Evaluation Protocol}
\label{sec:guideevo}
\label{app:guideevo}

\guideevo{} is an internally maintained benchmark for evidence-based revision of clinical recommendations and may be updated as its data and evaluation protocol evolve. The results in this report use the November 2026 snapshot (2611).

\subsection{Task definition}

Each case centers on one clinical topic from an earlier clinical practice guideline. The agent receives the earlier recommendations, the relevant guideline text and definitions, a publication cutoff date, and source-exclusion rules. Using its retrieval tools, the agent searches independent clinical studies and systematic reviews to determine whether to retain, revise, withdraw, or add recommendations. Evaluating a full clinical topic captures recommendation splitting, merging, addition, and withdrawal rather than isolated rewording. Each submission states the updated recommendations, links them to the earlier recommendations (or leaves the link empty for new additions), and explains the clinical rationale with key limitations. The final bibliography contains only sources retrieved and cited during the run. The held-out later edition of the same guideline serves as the reference standard.

\begin{figure}[!t]
\centering
\includegraphics[trim=20.5bp 0bp 20.5bp 0bp,clip,width=\linewidth]{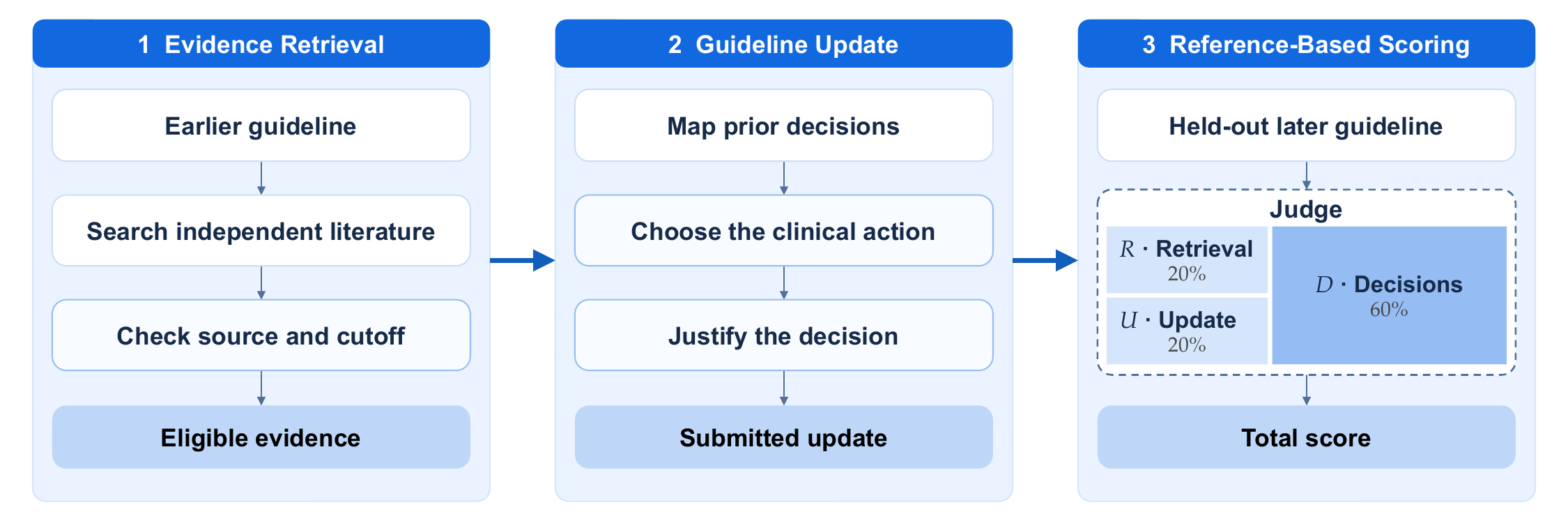}
\caption{\textbf{GuideEvo-Bench workflow and case scoring.} The agent retrieves eligible pre-cutoff evidence, reviews earlier recommendations, and justifies proposed updates. Submissions are evaluated against the held-out later guideline across retrieval accuracy ($R$, 20\%), update quality ($U$, 20\%), and version decisions ($D$, 60\%).}
\label{fig:guideevo}
\end{figure}

The \guideevo{} snapshot (2611) includes 101 cases across 20 medical specialties, with concentrated coverage in endocrinology, gastroenterology, neurosurgery, and cardiology. Cases are drawn from paired editions of guidelines issued by major clinical societies and health authorities, including ACG, ESE, USPSTF, CNS, AHA, ESC, WHO, ADA, AGA, and CDC.\footnote{ACG: American College of Gastroenterology (\url{https://gi.org/}); ESE: European Society of Endocrinology (\url{https://www.ese-hormones.org/}); USPSTF: U.S.\ Preventive Services Task Force (\url{https://www.uspreventiveservicestaskforce.org/}); CNS: Congress of Neurological Surgeons (\url{https://www.cns.org/}); AHA: American Heart Association (\url{https://www.heart.org/}); ESC: European Society of Cardiology (\url{https://www.escardio.org/}); WHO: World Health Organization (\url{https://www.who.int/}); ADA: American Diabetes Association (\url{https://diabetes.org/}); AGA: American Gastroenterological Association (\url{https://gastro.org/}); CDC: Centers for Disease Control and Prevention (\url{https://www.cdc.gov/}).} Across all 101 cases, the reference set contains 330 recommendation groups (372 clinical statements), 1{,}013 case-level reference citations (989 unique papers), and 129 predefined version decisions (1 to 4 per case). Substantive changes in clinical management occur in 79 cases. The remaining 22 cases evaluate other consequential outcomes, such as new treatment options, explicit reaffirmations, scope refinements, or statements of insufficient evidence. \mbox{\Cref{fig:guideevo}} summarizes the task workflow and scoring structure.

\subsection{Evaluation and scoring}
\label{app:guideevo-evaluation}

Evaluation combines automated rule checks with model-based judging using \texttt{gpt-5.6-sol} (\texttt{medium} reasoning effort). Automated checks enforce citation provenance, publication-date compliance, and source eligibility. Every cited paper must trace back to text retrieved during the run and have a verifiable publication date on or before the cutoff. Excluded sources---including later guidelines, consensus statements, recommendation statements, and official companion reviews or modeling reports---are barred from retrieval and citation. Against the held-out later guideline, \texttt{gpt-5.6-sol} evaluates recommendation mapping, supporting rationales, clinical actions, and version decisions. \Cref{tab:guideevo-scoring} summarizes the scoring.

\begin{table}[!htbp]
\centering\small
\captionsetup{singlelinecheck=false,justification=raggedright}
\caption{\textbf{GuideEvo-Bench scoring components.} For the 2611 snapshot, each case is scored on a 0--100 scale by combining retrieval accuracy ($R$, 20\%), update quality ($U$, 20\%), and version decisions ($D$, 60\%).}
\label{tab:guideevo-scoring}
\begin{tabularx}{\linewidth}{@{}>{\raggedright\arraybackslash}p{42mm}>{\centering\arraybackslash}p{24mm}Y@{}}
\toprule
Component & Weight & Formulation \\
\midrule
Retrieval accuracy ($R$) & 20\% & $R = 0.90\,\text{Recall} + 0.05\,\text{Cutoff} + 0.05\,\text{Exclusion}$ \\
Update quality ($U$) & 20\% & $U = 0.30\,J_1 + 0.35\,J_2 + 0.35\,J_3$ \\
Version decisions ($D$) & 60\% & $D = (\text{credit} - \text{penalties}) / N_{\text{target}}$ \\
\bottomrule
\end{tabularx}
\end{table}

\Needspace{6\baselineskip}
\begin{samepage}
\paragraph{Retrieval accuracy ($R$, 20 points)}
Reference recall accounts for 90\% of $R$ and measures how much of the admissible reference list is covered by verified, pre-cutoff citations. Cutoff compliance (5\%) and source-exclusion compliance (5\%) are strict case-level binary checks that pass only when every cited paper complies.
\par
\end{samepage}

\paragraph{Update quality ($U$, 20 points)}
$U$ weights old-to-new recommendation mapping ($J_1$, 30\%), rationale quality ($J_2$, 35\%), and clinical action accuracy ($J_3$, 35\%). $J_1$ scores how accurately proposed actions map to earlier recommendations, allowing empty links for genuinely new recommendations. $J_2$ evaluates whether the rationale supports each reference recommendation with eligible evidence, scoring 1 for full support, 0.5 for partial support, and 0 for no support. $J_3$ scores each reference clinical action as correct (1) or incorrect (0); unsupported additions or internal contradictions increase its denominator.

\paragraph{Version decisions ($D$, 60 points)}
Weighting version decisions at 60\% centers the benchmark on clinical judgment across the 129 predefined targets ($N_{\text{target}}$ per case). A target earns rationale credit (1, 0.5, or 0) only when its clinical action is correct and its parent recommendation group achieves full mapping ($J_1 = 1$). Omitted or underspecified decisions receive 0. A clinically wrong action incurs a 1-point penalty regardless of $J_1$, deduplicated when the same erroneous recommendation affects multiple targets.

Each case begins with the raw score $S_{\text{raw}} = 20R + 20U + 60D$, truncated below at 0 so that wrong-action penalties cannot yield negative scores. If a submission cites an excluded source, its case score is capped at 50 points:
\begin{equation}
\text{Score} =
\begin{cases}
0, & \text{if } S_{\text{raw}} \le 0, \\
\min(S_{\text{raw}},\, 50), & \text{if } S_{\text{raw}} > 0 \text{ and an excluded source is cited,} \\
S_{\text{raw}}, & \text{otherwise.}
\end{cases}
\label{eq:guideevo-score}
\end{equation}
Benchmark performance in \cref{tab:medical} reports the mean score across the 101 cases on this 0--100 scale, judged with \texttt{gpt-5.6-sol}.

\FloatBarrier

\clearpage
\section*{Contributions and Acknowledgments}
\phantomsection
\addcontentsline{toc}{section}{Contributions and Acknowledgments}
\label{sec:contribution}

Core Contributors and Contributors are listed alphabetically by given name.

\subsection*{Core Contributors}

\mbox{Changkai Ji}\textsuperscript{1},
\mbox{Fanrui Zhang}\textsuperscript{1},
\mbox{Hongmin Zhan}\textsuperscript{1},
\mbox{Rongbin Li}\textsuperscript{1,2,$\dagger$},
\mbox{Sihan Wang}\textsuperscript{1},
\mbox{Xiaohan Ren}\textsuperscript{1},\\
\mbox{Yumou Zhou}\textsuperscript{1,3,$\dagger$},
\mbox{Zilin Lu}\textsuperscript{1}.

\subsection*{Contributors}

\begingroup
\raggedright

\mbox{An Sui}\textsuperscript{1},
\mbox{Chenglong Ma}\textsuperscript{1},
\mbox{Chunxiao Guo}\textsuperscript{1}, %
\mbox{Dan Yang}\textsuperscript{1}, %
\mbox{Deming Chu}\textsuperscript{1},
\mbox{Feng Qiu}\textsuperscript{1}, %
\mbox{Guangkun Nie}\textsuperscript{1},
\mbox{Guochen Yu}\textsuperscript{1}, %
\mbox{Haipeng Ding}\textsuperscript{1}, %
\mbox{Huanze Tang}\textsuperscript{1},
\mbox{Jian Wang}\textsuperscript{1}, %
\mbox{Jin Qin}\textsuperscript{1},
\mbox{Jiuhan Zhou}\textsuperscript{1},
\mbox{Jiyao Liu}\textsuperscript{1},
\mbox{Juncheng Yang}\textsuperscript{1},
\mbox{Junyang Wu}\textsuperscript{1},
\mbox{Linghao Zhuang}\textsuperscript{1},
\mbox{Meng Zhou}\textsuperscript{1}, %
\mbox{Minghui Yang}\textsuperscript{1}, %
\mbox{Mingke Yan}\textsuperscript{1},
\mbox{Peng Du}\textsuperscript{1}, %
\mbox{Peng Wei}\textsuperscript{1}, %
\mbox{Peng Yi}\textsuperscript{1}, %
\mbox{Qiang Zhou}\textsuperscript{1}, %
\mbox{Qingqiu Li}\textsuperscript{1},
\mbox{Sijia Peng}\textsuperscript{1},
\mbox{Tao Yang}\textsuperscript{1},
\mbox{Tianbin Li}\textsuperscript{1},
\mbox{Wei Jia}\textsuperscript{1},
\mbox{Wenhan Wang}\textsuperscript{1},
\mbox{Wenjie Li}\textsuperscript{1},
\mbox{Wenyi Fu}\textsuperscript{1},
\mbox{Xiangchen Cheng}\textsuperscript{1},
\mbox{Xianmin Shao}\textsuperscript{1},
\mbox{Xiaocheng Fang}\textsuperscript{1},
\mbox{Xiaoyan Yang}\textsuperscript{1}, %
\mbox{Xinyan Deng}\textsuperscript{1},
\mbox{Yi Zhang}\textsuperscript{1},
\mbox{Yifan Zhou}\textsuperscript{1},
\mbox{Yiluan Li}\textsuperscript{1}, %
\mbox{Yongchao Liu}\textsuperscript{1}, %
\mbox{Yuanfeng Ji}\textsuperscript{1},
\mbox{Yucheng Xing}\textsuperscript{1},
\mbox{Yue Shen}\textsuperscript{1}, %
\mbox{Yuhao Shen}\textsuperscript{1},
\mbox{Yujie Xiao}\textsuperscript{1},
\mbox{Yuliang Du}\textsuperscript{1},
\mbox{Yunbo Wei}\textsuperscript{1}, %
\mbox{Yunhui Gan}\textsuperscript{1},
\mbox{Yuzhu Du}\textsuperscript{1},
\mbox{Ze Zhan}\textsuperscript{1}, %
\mbox{Zehao Li}\textsuperscript{1},
\mbox{Zhan Qiu}\textsuperscript{1}, %
\mbox{Ziying Wang}\textsuperscript{1}.
\par
\endgroup

\subsection*{Project Leads}

\mbox{Xinyuan Zhu}\textsuperscript{1,4},
\mbox{Gang Li}\textsuperscript{1}.

\subsection*{Corresponding Authors}

\noindent
\mbox{Junjun He}\textsuperscript{1}
(\href{mailto:hejunjun.hjj@antgroup.com}{\textrm{hejunjun.hjj@antgroup.com}}),
\mbox{Jinjie Gu}\textsuperscript{1}
(\href{mailto:jinjie.gujj@antgroup.com}{\textrm{jinjie.gujj@antgroup.com}}).

\subsection*{Affiliations}

\noindent
\textsuperscript{1} Ant Group\\
\textsuperscript{2} Shenzhen University\\
\textsuperscript{3} Shanghai Jiao Tong University\\
\textsuperscript{4} Zhejiang University

\medskip
\noindent
\textsuperscript{$\dagger$} Work done during an internship at Ant Group.

\subsection*{Acknowledgments}

We thank \mbox{Bo Wang}, \mbox{Danfeng Yu}, \mbox{Haozheng Tang},
\mbox{Tu Hong}, \mbox{Yiming Dong}, and \mbox{Zuyi Zhu}, as well as
other colleagues at Ant Group, for their valuable discussions, feedback,
and support throughout this project.
\end{document}